\PassOptionsToPackage{unicode}{hyperref}
\PassOptionsToPackage{hyphens}{url}

\PassOptionsToPackage{numbers,compress}{natbib}

\documentclass{article}

\usepackage[preprint]{neurips_2026}

\makeatletter
\renewcommand{\@notice}{}
\makeatother

\usepackage[utf8]{inputenc}
\usepackage[T1]{fontenc}
\usepackage{xcolor}
\usepackage{amsmath,amssymb}
\usepackage{graphicx}
\usepackage{booktabs,longtable,array}
\usepackage{enumitem}
\usepackage{placeins}
\usepackage{microtype}
\usepackage{xurl}
\usepackage{bookmark}
\usepackage{hyperref}

\hypersetup{
  hidelinks,
  pdfcreator={LaTeX}
}

\title{Optimizing RAG Performance through Regime-Dependent Causal Modeling}

\author{%
Wioletta Stobieniecka\thanks{Main contributor. Email: \texttt{splwis@amazon.com}}\qquad%
Lukasz Wolanski\thanks{Main contributor}\qquad%
Zmnako Awrahman\\%
\bfseries Bartosz Wieciech\qquad%
Marcin Czelej\qquad%
Victor Hugo Jaramillo Velasquez\\[0.4em]%
\mdseries Amazon Web Services (AWS)%
}

\date{}

\begin{document}

\maketitle

\begin{abstract}
Retrieval-Augmented Generation (RAG) systems combine information
retrieval with large language models to improve grounding,
factual consistency, and domain adaptation. In practice, however,
RAG performance depends on a heterogeneous set of interacting
design choices, including chunking strategy, embedding models,
retrieval methods, reranking, and generator selection, making
configuration optimization costly and difficult to interpret.

We propose a regime-dependent causal modeling framework for
analyzing how RAG component configurations affect downstream
system performance. The framework represents the RAG pipeline
as a Structural Causal Model (SCM), in which discrete
architectural choices define operational regimes and
continuous hyperparameters act conditionally within those
regimes. To estimate the performance mechanism, we employ
an interaction-aware generalized additive model that captures
nonlinear and regime-dependent effects while supporting
interventional and counterfactual reasoning over structurally
valid configuration changes.

Using 315 experimentally generated RAG configurations evaluated
on the COVID-QA question-answering benchmark, we demonstrate
that estimated performance effects are highly
configuration-dependent. Counterfactual analysis of the
top-$7$ retained alternatives per configuration identifies
language model selection, chunking strategy, and retrieval
strategy as the main sources of estimated improvement potential.
Language model modifications exhibit the largest average
counterfactual gains, while chunking modifications provide
broadly applicable improvement opportunities. Retrieval
strategy exhibits substantial effect heterogeneity, whereas
retrieval depth offers more moderate improvements and
reranker selection shows comparatively limited benefits.
These findings demonstrate how regime-aware causal modeling
can move beyond predictive performance estimation to identify
promising configuration changes and support more principled,
configuration-specific optimization of RAG systems.
\end{abstract}


\section{Introduction}

Retrieval-Augmented Generation (RAG) has emerged as a widely adopted architecture for building knowledge-grounded large language model (LLM) applications~\cite{lewis2020rag,gao2023rag}. In a typical RAG pipeline, source documents are transformed into searchable representations during ingestion and relevant evidence is retrieved at inference time to condition the response generation process. By augmenting autoregressive language models with external retrieval mechanisms, RAG systems can improve factual consistency, reduce reliance on purely parametric knowledge, and support adaptation to evolving or domain-specific corpora~\cite{khandelwal2020generalization}. However, this architecture also introduces a large and highly structured configuration space spanning chunking strategies, embedding models, retrieval regimes, reranking components, and generation models.

A practical RAG system includes multiple interacting components: document parsing, chunking, dense or sparse embedding, vector indexing, retrieval, optional reranking, and answer generation. Each component exposes configuration choices and hyperparameters, such as chunk size, overlap, embedding model, search type, number of retrieved documents, utilized reranker model, and generator model. These choices do not act independently. For example, the effect of chunk size depends on the chunking strategy, the effect of a dense embedding model depends on whether the system uses dense or hybrid search, and the benefit of reranking depends on the retrieval regime and number of retrieved passages.

This conditional structure makes RAG optimization difficult. Exhaustively evaluating all admissible configurations is often computationally infeasible due to the size and conditional structure of the intervention space and the choice of one setting impacts the choice of settings in the downstream dependant elements. At the same time, purely correlational analyses provide limited insight into which configuration changes actually drive downstream performance differences. In practice, a relevant question is often not only which configurations performed well in observed experiments, but what would happen if a specific system were modified in a particular way while preserving the surrounding operational regime.

To address this problem, we model the RAG configuration analysis as a structured intervention-response modeling task. We use a limited number of experimentally evaluated configurations to estimate a regime-dependent structural response model that can subsequently be used for scalable counterfactual evaluation over previously unevaluated but admissible configurations. Each configuration variable is interpreted as a potential intervention target, while the downstream evaluation metric is treated as the system outcome.

Because many hyperparameters are only meaningful under specific upstream design choices, we represent the RAG pipeline as a regime-dependent Structural Causal Model (SCM), where discrete architectural decisions define operational regimes and continuous or quasi-continuous hyperparameters act conditionally within those regimes. Unlike classical observational causal inference settings, the upstream intervention structure in the present framework is specified by experimental design rather than inferred from observational data. Consequently, the SCM is used primarily as a formal framework for modeling structured interventions, regime-dependent response mechanisms, and counterfactual configuration changes in configurable RAG systems.

Structural Causal Models (SCMs) provide a principled framework for reasoning about interventions, counterfactuals, and heterogeneous response mechanisms~\cite{pearl2009,peters2017}. To estimate the downstream structural response equation, we employ a Generalized Additive Model (GAM), a semiparametric modeling framework originally introduced by Hastie and Tibshirani~\cite{hastie1986} and later extensively developed by Wood~\cite{wood2017}. GAMs are particularly well suited for this setting because they combine nonlinear expressiveness with interpretable smooth effects, allowing localized analysis of regime-dependent configuration effects while avoiding the opacity of highly overparameterized black-box estimators.

Our contributions are as follows:
\begin{itemize} 
\item We formulate RAG configuration analysis as a regime-dependent structural intervention problem in which valid configuration changes are constrained by operational retrieval and chunking regimes. \item We introduce a hybrid semiparametric Structural Causal Model (SCM) for configurable RAG systems, combining experimentally specified intervention mechanisms with a learned regime-dependent structural response equation. 
\item We estimate the downstream response mechanism using an interaction-aware generalized additive model (GAM), enabling interpretable modeling of nonlinear and heterogeneous configuration effects. 
\item We demonstrate how a limited number of experimentally evaluated RAG configurations can be used to construct a structural response model supporting scalable counterfactual evaluation over previously unevaluated admissible configurations. 
\item We provide empirical evidence that RAG performance effects are strongly regime-dependent, with chunking strategy and retrieval regime changes often producing substantially larger effects than isolated local hyperparameter adjustments. 
\end{itemize}

\section{Background}

\subsection{Retrieval-Augmented Generation}

A RAG system can be divided into two phases: ingestion and inference.

During ingestion, documents are parsed, split into chunks, embedded into vector representations, and stored in a searchable knowledge base. The complexity of this phase depends on document structure, file format, modality, domain-specific semantics, and the chunking strategy used to segment the content.

During inference, the system receives a user query and executes two high-level steps. First, a retriever identifies passages or documents that are likely to be relevant to the query. Second, a generator conditions on the query and retrieved evidence to produce an answer.

Modern retrieval pipelines may use sparse search, dense search, or a hybrid combination of both. Dense retrieval typically relies on bi-encoder embedding models trained with contrastive learning, while sparse retrieval may use classical or transformer-based sparse representations. Hybrid search combines both views of relevance and requires a fusion mechanism. A reranker may then be applied as a refinement step. Unlike bi-encoders, rerankers commonly use cross-encoder architectures that jointly encode the query and each candidate passage, producing more precise relevance scores at higher computational cost.

Reranking is especially relevant because simply increasing the number of retrieved documents does not necessarily improve final answer quality. Prior work on long-context behavior shows that language models may fail to use relevant information effectively when it appears in unfavorable positions or when the context window becomes saturated~\cite{liu2023lost}. Thus, retrieval recall, context length, reranking quality, and generation behavior interact in nontrivial ways.

\begin{figure}[t]
  \centering
  \includegraphics[width=\linewidth]{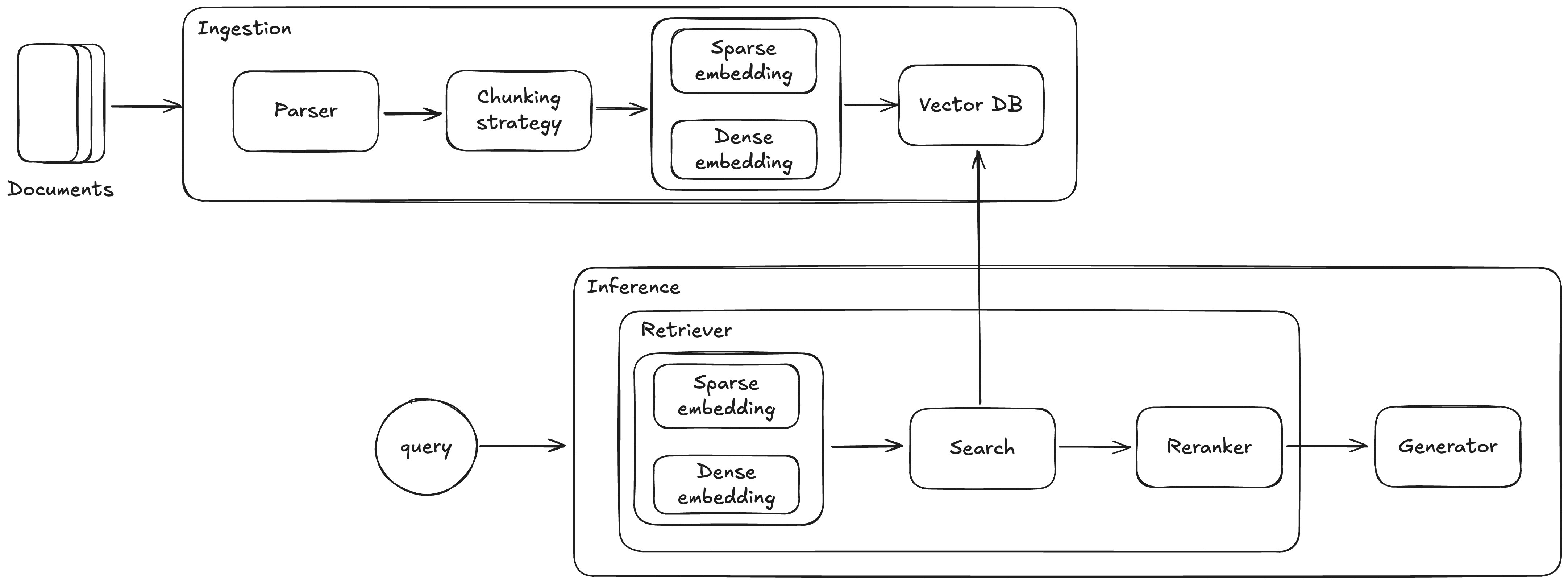}
  \caption{Stages and components of a RAG system. The vector database connects ingestion and inference by storing document chunks as searchable representations.}
  \label{fig:rag-stages}
\end{figure}

\subsection{Structural Causal Models}

A Structural Causal Model represents a system through variables, structural equations, and exogenous noise terms. For variables $X_1,\ldots,X_n$, each variable is generated as
\[
  X_i = f_i\!\left(Pa(X_i), U_i\right),
\]
where $Pa(X_i)$ denotes the direct causes of $X_i$ and $U_i$ denotes exogenous factors not explicitly modeled such as difficulty of individual questions or randomness in LLM generation. The corresponding Directed Acyclic Graph (DAG) encodes assumed causal dependencies between variables.

SCMs support reasoning about interventions. While observational conditioning, $P(Y \mid X=x)$, describes associations in observed data, interventional quantities, $P(Y \mid do(X=x))$, describe the effect of actively setting a variable to a value. This distinction is central when the goal is to evaluate hypothetical configuration changes rather than merely summarize correlations among observed configurations.

The proposed SCM is estimated from experimentally generated RAG configurations rather than passive observational data. Consequently, causal effects are interpreted as responses to explicit system design interventions within a constrained configuration space.

Our formulation is additionally related to modern semiparametric causal inference frameworks~\cite{peters2017}, where structural equations may be approximated using flexible statistical estimators rather than strictly parametric models. In this work, the downstream RAG performance mechanism is estimated empirically while preserving the intervention and counterfactual semantics of the SCM.

\subsection{Regime-Dependent Configuration Spaces}

RAG hyperparameters form a structured intervention space. Some variables are globally defined, such as generator model or search type. Others are only active in specific regimes. For example, chunk size and overlap may be defined for word-based or sentence-based chunking, while semantic chunking introduces different parameters such as breakpoint threshold, buffer size, and minimum chunk size.

We therefore use the term regime-dependent SCM to describe an SCM in which at least one structural equation varies as a function of discrete configuration variables. In this setting, causal effects are conditional on the regime in which they are evaluated. A change in chunk size cannot be interpreted independently of the active chunking strategy, and a change in embedding model cannot be interpreted independently of the active search mode.

\section{Related Work}

Recent work has investigated how RAG configuration choices affect downstream performance. Hsia et al.~\cite{hsia2024ragged} introduce RAGGED, a framework for systematic RAG evaluation through controlled experiments, component ablations, and large-scale benchmarking. Their work highlights the importance of studying interactions between retrievers, language models, and context settings. Broader surveys of retrieval-augmented generation systems further emphasize that retrieval quality, chunking strategy, retrieval depth, and retrieval-conditioning mechanisms remain central determinants of downstream generation performance~\cite{gao2023rag,sharma2025ragsurvey}.

Kre{\ss} et al.~\cite{kress2025retrieval} focus on retrieval-level evaluation and introduce a component-level benchmarking framework for analyzing retrieval quality, retrieval size, and configuration sensitivity. Their results emphasize that retrieval design is a major determinant of end-to-end RAG performance.

Li et al.~\cite{li2025enhancing} evaluate core RAG components, including retrieval granularity, chunking, retrieval strategy, and model scale. They find that retrieval relevance and chunk-level design have substantial impact on factuality and coherence, often producing larger gains than increasing generator model size.

Ammar et al.~\cite{ammar2025optimizing} analyze how RAG hyperparameters affect both performance and efficiency. Their experiments compare retrieval backends, chunking policies, overlap, reranking, and generation parameters across multiple evaluation metrics. They show that retrieval backend and chunking policy are among the strongest drivers of performance, while generation hyperparameter tuning often yields diminishing returns after retrieval quality is improved.

These studies provide valuable empirical evidence, but they primarily rely on benchmarking and correlational comparisons. In contrast, our work explicitly formulates RAG configuration analysis as a causal problem, enabling valid reasoning about interventions and counterfactual configuration changes under regime-specific constraints.

\section{Methodology}

\subsection{Experimental Data}

The data used in this study consist of two components. The first component contains question-answer pairs and reference documents for RAG evaluation. We use a dataset from RAGBench~\cite{friel2025ragbench}, specifically Covid-QA~\cite{moller2020covidqa}, a question-answering dataset derived from scientific literature on COVID-19 and annotated by biomedical experts.

The second component consists of sampled RAG configurations. In the ingestion stage, we sample configurations for document chunking and embedding. In the inference stage, we sample configurations for retrieval, reranking, and generation. Generated answers are evaluated using answer correctness and answer accuracy metrics from RAGAS~\cite{es2023ragas} (version \texttt{0.3.9}), which combines LLM-based assessment with retrieval-oriented evaluation criteria. The evaluation employed \texttt{amazon.nova-micro-v1:0} as the language model judge, with temperature set to \texttt{0}. Configuration-level performance was computed by aggregating evaluation scores across
the benchmark questions. This aggregated score
served as the outcome variable in the subsequent
causal analysis.

\subsection{Configuration Space}

Table~\ref{tab:config-space} summarizes the configuration
space considered in this work. The space is not fully
factorial, as several variables are conditionally active
depending on upstream architectural choices. For example,
semantic chunking activates breakpoint threshold, buffer
size, and minimum chunk size, whereas word, sentence,
and recursive chunking activate chunk-size parameters
with different units.

The dense embedding models also differ substantially
in capacity: Qwen3-Embedding-0.6B contains approximately
600 million parameters, compared with approximately
137 million for Jina Embeddings v2 Base EN.
Although these differences may affect retrieval quality
and computational requirements, model size is not
treated as an independent causal variable. Instead,
embedding model selection is modeled as a categorical
configuration choice.

\begin{table}[t]
\centering
\footnotesize
\setlength{\tabcolsep}{3pt}
\renewcommand{\arraystretch}{1.08}
\caption{RAG configuration space used for causal analysis. Ranges are written as $(\min,\max,\text{step})$ where applicable.}
\label{tab:config-space}
\begin{tabular}{@{}>{\raggedright\arraybackslash}p{0.17\linewidth}>{\raggedright\arraybackslash}p{0.21\linewidth}>{\raggedright\arraybackslash}p{0.40\linewidth}>{\raggedright\arraybackslash}p{0.14\linewidth}@{}}
\toprule
Component & Variable & Values & Active regime \\
\midrule
Chunking & Type & semantic, sentence, word, recursive & global \\
Chunking & Chunk size & word: $(100,400,10)$; recursive: $(400,2500,50)$; sentence: $(2,15,1)$ & non-semantic chunkers \\
Chunking & Overlap & bounded by chunk size & word, sentence \\
Chunking & Breakpoint threshold & $(60,90,5)$ & semantic \\
Chunking & Minimum chunk size & $(300,800)$ & semantic \\
Chunking & Buffer size & $(0,2)$ & semantic \\
Dense embedding & Model & qwen3-0.6B \cite{zhang2025qwen3}, jina-embeddings-v2-base-en \cite{gunther2023jina} & dense or hybrid search \\
Sparse embedding & Model & splade-v3 \cite{lassance2024splade} & sparse or hybrid search \\
Search & Type & dense, sparse, hybrid & global \\
Search & Retrieved documents & $(5,20,5)$ & global \\
Reranking & Model & cohere.\allowbreak rerank-v3 \cite{cohere2024rerank}, amazon.\allowbreak rerank-v1 \cite{aws2024rerank}, n/a & inference \\
Generation & LLM & Claude Haiku 4.5 \cite{anthropic2025haiku}, Amazon Nova Pro \cite{aws2025nova} & inference \\
\bottomrule
\end{tabular}
\end{table}

\subsection{Notation and Regime Structure}

Let
\[
X = (X^{(c)}, X^{(r)}, X^{(g)})
\]
represent the full configuration vector, where:
\begin{itemize}
  \item $X^{(c)}$ denotes chunking-related variables,
  \item $X^{(r)}$ denotes retrieval and reranking variables,
  \item $X^{(g)}$ denotes generation-related variables.
\end{itemize}

We further define discrete governing regime variables
\[
R = (R_c, R_r),
\]
where $R_c$ denotes the chunking regime and $R_r$ denotes the retrieval regime.

Each regime activates a valid intervention subspace
\[
\mathcal{X}(R) \subseteq \mathcal{X},
\]
where $\mathcal{X}$ denotes the global configuration space.

For example:
\begin{itemize}
  \item semantic chunking activates breakpoint threshold, buffer size, and minimum chunk size;
  \item word and sentence chunking activate chunk-size and overlap variables;
  \item dense retrieval activates dense embedding variables;
  \item sparse retrieval activates sparse embedding variables;
  \item hybrid retrieval activates both dense and sparse representations.
\end{itemize}

Inactive variables are treated as undefined rather than missing.

\textbf{Definition (Admissible Intervention)}

An intervention $do(X=x)$ is admissible if all activated variables belong to the valid parameter subspace induced by the governing regime variables:
\[
x \in \mathcal{X}(R).
\]

This formulation differs from unconstrained hyperparameter optimization because interventions are evaluated conditionally within regime-specific configuration spaces.

\subsection{Causal Formulation}

Let $Y$ denote the RAG performance outcome, measured as mean answer correctness. Let $X$ denote the vector of configuration variables.

We model the system as a regime-dependent Structural Causal Model (SCM) in which at least one structural equation varies as a function of governing regime variables.

The upstream configuration variables are known by construction because they are sampled or deterministically constrained by the experimental design. The unknown component is the outcome mechanism governing downstream RAG performance.

The outcome equation is written as
\[
\operatorname{logit}(Y)
=
f_{\theta_r}(X_r)
+
\varepsilon_r,
\]
where:
\begin{itemize}
  \item $r$ indexes the active configuration regime,
  \item $X_r$ denotes the active regime-specific configuration subspace,
  \item $f_{\theta_r}$ denotes the regime-dependent structural equation,
  \item $\varepsilon_r$ denotes an exogenous disturbance term.
\end{itemize}

This formulation explicitly allows different regimes to induce different structural mechanisms. Consequently, causal effects are not assumed to be globally invariant across all RAG configurations.

The resulting SCM is hybrid in nature: upstream mechanisms are specified by experimental design, while the downstream outcome mechanism is estimated empirically.

\subsection{Outcome Model}

We estimate the structural equation governing RAG performance using a Generalized Additive Model (GAM) with a logit link.

The model is interpreted not merely as a predictive estimator but as an empirical approximation of the structural mechanism associated with the outcome variable within the SCM.

The structural equation is given by
\[
\operatorname{logit}(Y)
=
\beta_0
+
\sum_j f_j(X_j)
+
\sum_{k,l} f_{kl}(X_k,X_l)
+
\varepsilon,
\]
where:
\begin{itemize}
  \item $f_j(\cdot)$ denotes nonlinear smooth effects,
  \item $f_{kl}(\cdot,\cdot)$ denotes interaction smooths,
  \item and $\varepsilon$ denotes an additive latent disturbance term.
\end{itemize}

Categorical variables include chunking type, retrieval type, embedding model, reranker model, and generator model. Inactive variables are represented explicitly through regime-aware activation rules rather than generic missing-value imputation.

Numerical variables are normalized within valid regime-specific ranges. For example, chunk size is normalized separately for word, sentence, and recursive chunking strategies, while semantic-only parameters remain inactive outside semantic chunking regimes.

The model includes:
\begin{itemize}
  \item categorical main effects;
  \item global smooth effects for retrieval depth;
  \item chunking-regime-specific smooth functions;
  \item semantic-regime-specific smooth functions;
  \item interaction terms capturing retrieval-embedding and regime-dependent effects.
\end{itemize}

This formulation follows the broader class of semiparametric additive models introduced by Hastie and Tibshirani~\cite{hastie1986} and later formalized extensively by Wood~\cite{wood2017}. Within the present framework, the GAM is interpreted not merely as a predictive model but as an empirical approximation of the regime-dependent structural equation governing the downstream outcome variable.
The use of GAMs is motivated by several considerations.

First, GAMs provide nonlinear expressiveness while preserving interpretability of localized causal effects. The use of flexible semiparametric estimators within structural causal frameworks is consistent with modern causal inference literature emphasizing nonlinear and heterogeneous causal mechanisms~\cite{pearl2009,peters2017}.

Second, smooth terms allow visualization of regime-specific effects and interaction surfaces.

Third, interaction-aware smooths allow structural mechanisms to vary across operational regimes rather than assuming globally invariant treatment effects.

Finally, GAMs provide substantially greater transparency than highly overparameterized black-box estimators. Although neural architectures could approximate more complex nonlinear relationships, they complicate interpretation of individual interventions and counterfactual responses.

\subsection{Modeling Assumptions}

The proposed SCM relies on the following assumptions.

\textbf{Assumption 1 (Acyclicity).}
The configuration graph is a Directed Acyclic Graph (DAG).

\textbf{Assumption 2 (Regime Validity).}
Activated variables are conditionally independent of inactive variables given the governing regime variables.

\textbf{Assumption 3 (Latent Additivity).}
The exogenous disturbance associated with the outcome variable is additive on the latent logit scale.

\textbf{Assumption 4 (Regime Stability).}
The learned structural equation is locally stable within the evaluated configuration regimes.

\textbf{Assumption 5 (Measurement Adequacy).}
The observed evaluation metrics provide sufficiently informative approximations of downstream RAG quality.

\subsection{Counterfactual Procedure}

Counterfactual evaluation follows the standard three-step SCM procedure.

First, in the abduction step, we infer the unit-level disturbance from the observed configuration:
\[
  U_Y = \operatorname{logit}(Y_{\mathrm{obs}}) - f_{\theta}(X_{\mathrm{obs}}).
\]

Second, in the intervention step, we apply a valid configuration change $do(X=x_{\mathrm{cf}})$. Regime constraints are enforced during this step. For example, switching from sentence chunking to semantic chunking deactivates sentence-specific chunk size and overlap variables and activates semantic-specific parameters.

Third, in the prediction step, we evaluate the counterfactual outcome:
\[
  Y_{\mathrm{cf}} =
  \sigma\!\left(f_{\theta}(X_{\mathrm{cf}}) + U_Y\right),
\]
where $\sigma(\cdot)$ denotes the sigmoid function. The individual counterfactual effect is then
\[
  \Delta_i = Y_{\mathrm{cf}} - Y_{\mathrm{obs,reconstructed}}.
\]

We additionally define the expected regime-conditional intervention effect as
\[
\tau(r,x)
=
\mathbb{E}
\left[
Y(do(X=x)) - Y
\mid R=r
\right],
\]
which measures the expected effect of an admissible intervention within a fixed operational regime.

This formulation follows the standard SCM interpretation of counterfactual reasoning introduced by Pearl~\cite{pearl2009}, where interventions modify structural equations while preserving latent exogenous disturbances inferred during the abduction step.

\section{Results}

\subsection{Model Diagnostics}

We evaluate the fitted outcome model on both the latent logit scale and the observed outcome scale. The latent residuals,
\[
  \varepsilon = \operatorname{logit}(Y) - f_{\theta}(X),
\]
are approximately centered around zero across fitted values and numerical predictors. Residual plots do not show strong remaining nonlinear trends or major heteroskedasticity, suggesting that the model captures the dominant structure in the evaluated configuration space.

The latent noise distribution is approximately Gaussian in the central quantiles, with moderate deviations in the tails. Observed-scale residuals,
\[
  Y - \sigma(f_{\theta}(X)),
\]
are also centered around zero and do not exhibit major calibration artifacts.

The fitted model achieves:
\[
  R^2 = 0.9318, \qquad
  \mathrm{RMSE} = 0.0078, \qquad
  \mathrm{MAE} = 0.0062.
\]
These diagnostics support the use of the GAM-based structural equation for interventional and counterfactual analysis within the sampled configuration space. However, effects in sparsely sampled regimes should still be interpreted with appropriate caution.

\subsection{Counterfactual Experiments}

To investigate the potential for improving individual RAG
pipeline configurations, we conducted counterfactual
experiments using the fitted structural causal model (SCM).
For each observed configuration, we generated feasible
counterfactual alternatives by modifying pipeline components
while preserving the estimated exogenous factors inferred
during the abduction step. This abduction--action--prediction
procedure enables configuration-specific comparisons between
observed and counterfactual outcomes under the fitted model.

Counterfactual modifications were constrained by the
structural dependencies of the RAG pipeline. In particular,
changes to higher-level architectural decisions required
compatible assignments of dependent hyperparameters, ensuring
that the resulting configurations remained feasible.

For each observed configuration, candidate counterfactuals
were ranked according to their estimated individual effects
on answer accuracy. The top-$k$ alternatives were retained,
with $k=7$. To examine optimization opportunities at the
component level without disclosing individual model
comparisons, the retained counterfactual modifications were
grouped into five categories: language model selection,
chunking strategy, retrieval strategy, retrieval depth,
and reranker selection.

For each observed configuration and component group, we
identified the retained counterfactual alternative with
the largest estimated individual effect. This ensures
that each configuration contributes at most one observation
to the component-level analysis, avoiding disproportionate
weighting of configurations with multiple retained
alternatives from the same group. The selected effects
were subsequently aggregated across configurations.

Table~\ref{tab:counterfactual_summary} reports the coverage
of each component group among the retained top-$7$ alternatives,
the mean baseline and counterfactual accuracy, the mean and
median best counterfactual effects, their standard deviations,
the mean relative lift, and the percentage of configurations
exhibiting a positive best effect. For comparison, the table
also reports the mean effect across retained alternatives,
averaged first within each configuration--component pair
and then across configurations.

The mean observed accuracy across all 315 configurations
is 37.39\%. Counterfactual effects are computed relative to
the reconstructed outcome of each observed configuration,
which, by construction, recovers the observed outcome
through the abduction step of the SCM. For each component
group, baseline accuracy is defined as the mean observed
accuracy across configurations contributing to that group's
aggregate, whereas counterfactual accuracy corresponds to
the mean estimated outcome under the best retained
alternative within each configuration--component pair.
Relative lift is calculated at the individual configuration
level before aggregation.

Except for coverage, all reported statistics are conditional
on the component group appearing among the retained top-$7$
alternatives. Consequently, component-specific baseline
accuracies may differ due to differences in the sets of
contributing configurations. The reported statistics
therefore characterize the estimated optimization
opportunities identified by the counterfactual selection
procedure rather than unconditional causal effects of
modifying a component across all configurations.

\FloatBarrier
\begin{table}[t]
\centering
\footnotesize
\setlength{\tabcolsep}{3pt}
\renewcommand{\arraystretch}{1.08}
\caption{Component-level counterfactual improvement analysis
based on the top-$7$ retained alternatives per observed
configuration ($k=7$).
Coverage denotes the percentage of configurations with at
least one retained alternative in the corresponding component
group. Baseline and counterfactual accuracy denote the mean
observed and estimated counterfactual outcomes, respectively,
across contributing configurations.
Best-effect statistics are calculated using the highest
estimated individual effect within each configuration--component
pair. Mean candidate effect is calculated by first averaging
retained alternatives within each pair and then across
configurations. Absolute effects are reported in percentage
points (pp). All outcome and effect statistics are conditional
on component-group coverage.}
\label{tab:counterfactual_summary}
\resizebox{\linewidth}{!}{%
\begin{tabular}{@{}lrrrrrrrrr@{}}
\toprule
Component group
& Coverage (\%)
& Baseline (\%)
& CF accuracy (\%)
& Mean best (pp)
& Median best (pp)
& SD (pp)
& Lift (\%)
& Improved (\%)
& Mean cand. (pp) \\
\midrule
LLM selection
& 52.06 & 36.13 & 38.26
& +2.12 & +3.23 & 2.48 & +6.27 & 82.93 & +2.12 \\

Chunking strategy
& 100.00 & 37.39 & 39.06
& +1.67 & +1.49 & 1.58 & +4.63 & 90.48 & +1.06 \\

Retrieval strategy
& 97.78 & 37.46 & 38.76
& +1.30 & +0.14 & 1.88 & +3.77 & 69.48 & +1.26 \\

Retrieval depth
& 97.46 & 37.46 & 38.03
& +0.57 & +0.89 & 0.89 & +1.58 & 78.18 & +0.57 \\

Reranker selection
& 96.51 & 37.60 & 37.71
& +0.11 & +0.06 & 0.17 & +0.31 & 67.11 & 0.00 \\
\bottomrule
\end{tabular}%
}
\end{table}

\subsubsection{Interpretation}

The counterfactual analysis reveals differences in both
the magnitude and prevalence of estimated optimization
opportunities across RAG pipeline components.

First, language model selection exhibits the largest mean
best counterfactual improvement among the examined component
groups. Language model modifications appear among the retained
top-$7$ alternatives for 52.06\% of evaluated configurations.
Within this subset, mean accuracy increases from an observed
baseline of 36.13\% to an estimated counterfactual accuracy
of 38.26\%, yielding a mean best improvement of $+2.12$
percentage points and a mean relative lift of 6.27\%.
Furthermore, 82.93\% of the covered configurations exhibit
a positive estimated effect. However, the relatively large
standard deviation (2.48 pp) indicates substantial
heterogeneity in the magnitude of these improvements.
Thus, language model selection represents an important
optimization dimension, although its benefits depend on
the surrounding pipeline configuration.

Second, chunking strategy emerges as a particularly promising
and broadly applicable optimization dimension. Chunking-related
modifications appear among the retained top-$7$ alternatives
for all evaluated configurations. Mean accuracy increases
from an observed baseline of 37.39\% to an estimated
counterfactual accuracy of 39.06\%. The mean best improvement
reaches $+1.67$ percentage points, with a median improvement
of $+1.49$ percentage points and a mean relative lift of
4.63\%. Notably, 90.48\% of configurations exhibit a positive
best counterfactual effect, the highest proportion among
the examined component groups. These findings suggest that
adjustments to document segmentation can frequently improve
downstream answer accuracy. Nevertheless, the standard
deviation of 1.58 pp indicates that the magnitude of these
benefits remains configuration-dependent.

Third, retrieval strategy also contributes substantially
to counterfactual improvement potential. Retrieval-related
modifications appear among the retained alternatives for
97.78\% of configurations. Within this subset, mean accuracy
increases from an observed baseline of 37.46\% to an estimated
counterfactual accuracy of 38.76\%, yielding a mean best
improvement of $+1.30$ percentage points and a mean relative
lift of 3.77\%. However, the median best effect is only
$+0.14$ pp, considerably smaller than the mean, while the
standard deviation reaches 1.88 pp. This difference indicates
an uneven distribution of estimated effects, with relatively
large improvements in some configurations and much smaller
effects in others. Moreover, 69.48\% of covered configurations
exhibit positive effects. These results reinforce the
importance of configuration-dependent retrieval optimization
rather than assuming that a particular retrieval strategy
is universally superior.

Fourth, retrieval depth provides more moderate
improvement opportunities. Modifications to the
number of retrieved documents appear among the
retained alternatives for 97.46\% of configurations.
The mean best improvement is +0.57 percentage
points, with a median effect of +0.89 pp and
a mean relative lift of 1.58\%. Positive effects
occur in 78.18\% of covered configurations.
Compared with chunking and retrieval strategy,
retrieval depth exhibits a lower standard deviation
(0.89 pp), suggesting a narrower distribution
of estimated effects. These findings indicate
that retrieval depth can serve as an incremental
optimization parameter, although improvements
are not guaranteed across all configurations.

Finally, reranker selection exhibits the smallest
mean best counterfactual effect. Although
reranker-related modifications appear among the
retained top-$7$ alternatives for 96.51\% of
configurations, the mean best improvement is
only +0.11 percentage points, corresponding
to a 0.31\% relative lift. The median best
effect is +0.06 pp, and 67.11\% of covered
configurations exhibit a positive effect.
The mean effect across retained reranker
alternatives is approximately zero, indicating
that the modest benefits of the best selected
modifications do not translate into a substantial
average effect across the evaluated alternatives.
These results suggest that reranker selection
offers comparatively limited improvement
potential within the examined configuration space.

Overall, the counterfactual experiments identify
language model selection, chunking strategy,
and retrieval strategy as the most influential
component groups in terms of estimated
configuration-specific improvement potential.
Language model modifications yield the largest
mean best effects, whereas chunking modifications
combine substantial estimated gains with
universal coverage among the retained alternatives
and a high proportion of positive effects.
Retrieval strategy exhibits meaningful but
more heterogeneous improvement opportunities,
while retrieval depth provides smaller,
incremental benefits. Reranker selection
shows comparatively limited gains.

Importantly, these findings do not imply that
any individual component setting is universally
optimal. Rather, the variability of counterfactual
effects demonstrates that performance improvements
depend on the observed pipeline configuration.
The results therefore support the use of
configuration-specific, causally informed
optimization strategies for RAG systems.

\section{Limitations}

The validity of counterfactual reasoning depends on the correctness of the assumed causal graph, the regime structure, and the learned outcome mechanism. Although upstream variables are controlled by experimental design, the outcome mechanism is estimated empirically and may omit higher-order interactions or unmeasured sources of variation.

The present study also focuses on a limited configuration space and one public benchmark dataset. Results may differ across domains, document types, retrieval backends, evaluation metrics, and production constraints. In particular, sparse regimes with fewer observations may exhibit higher uncertainty.

Finally, this work focuses on descriptive and diagnostic causal reasoning. It estimates the effects of configuration changes but does not yet solve a full prescriptive optimization problem. Future work could extend the framework toward constrained causal optimization, incorporating objectives such as latency, cost, memory footprint, fairness, or environmental impact.

\section{Future Work}

Future work can extend the framework in several directions. First, broader benchmark coverage would allow evaluation across domains with different document structures, retrieval characteristics, and query distributions. Second, uncertainty-aware semiparametric causal estimation could provide confidence intervals for interventional and counterfactual effects, improving the reliability of downstream decision-making under limited experimental budgets. Third, the SCM could be integrated with multi-objective optimization to recommend admissible configurations under explicit cost, latency, and quality constraints. Such an approach would support budget-aware RAG optimization, where only a limited subset of configurations can be evaluated experimentally. Another promising direction is reinforcement learning under causal and regime-dependent intervention constraints, where the system learns adaptive configuration policies while respecting valid configuration dependencies. This would enable continual RAG optimization in production environments where workloads, retrieval conditions, and document collections evolve over time.

\section{Conclusion}

We presented a regime-dependent causal framework for analyzing
and optimizing Retrieval-Augmented Generation (RAG) systems.
By representing the RAG pipeline as a Structural Causal Model
(SCM) and estimating its performance mechanism using an
interaction-aware generalized additive model, the framework
enables interventional and counterfactual reasoning over
structurally valid configuration changes.

The empirical analysis demonstrates that RAG performance
effects are highly configuration-dependent. The counterfactual
experiments identify language model selection, chunking
strategy, and retrieval strategy as the principal sources
of estimated improvement potential. Language model changes
yield the largest average gains, while chunking modifications
offer broadly applicable improvement opportunities.
Retrieval strategy exhibits substantial effect heterogeneity,
whereas retrieval depth provides more moderate gains and
reranker selection shows comparatively limited improvement
potential. These findings suggest that RAG optimization
should not be treated as independent hyperparameter tuning,
but rather as a structured causal problem governed by
component interactions and regime-specific constraints.

Overall, the proposed methodology provides a foundation
for diagnosing RAG behavior, identifying promising
configuration changes, and prioritizing optimization
experiments. Future work will investigate the use of
causal effect estimates for prescriptive configuration
selection under computational, latency, and operational
constraints, as well as the generalizability of the
framework across datasets and RAG architectures.

\end{document}